\documentclass[10pt,twocolumn]{article}

\PassOptionsToPackage{numbers,square,sort&compress}{natbib}
\usepackage[preprint]{antintlpaper}
\usepackage[utf8]{inputenc}
\usepackage{nicefrac}
\usepackage{xspace}
\usepackage{pifont}
\usepackage{placeins}
\newcommand{\adislaw}{\textsc{ADIS-Law}\xspace}

\AntTitle{ADIS-Law: Unified Scaling Laws for Annealing-Phase Domain Injection in Large Language Models}
\AntRunningTitle{ADIS-Law: Annealing-Phase Domain Injection}
\AntAuthors{Lyuxin Xue \and Hui Cai \and Xiaoyun Feng \and Xuanwei Hu \and Jiangming Yang \and Wei Wu\texorpdfstring{\textsuperscript{*}}{} \and
  Xin Zhang\texorpdfstring{\textsuperscript{*}}{}}
\AntAffiliations{Ant International}
\AntLogo{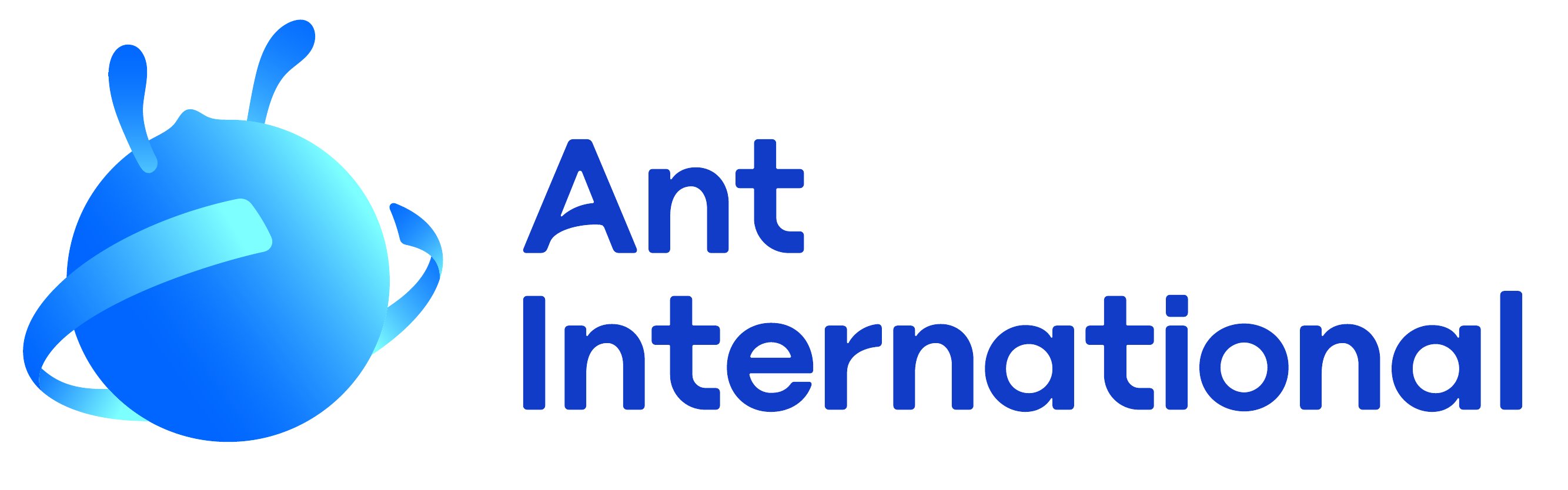}
\AntContact{\texttt{\{xuelyuxin.xlx, congyue.ww, evan.zx\}@ant-intl.com}}
\AntFirstPageNote{\textsuperscript{*}\,Corresponding author.}
\AntDate{}
\AntAbstract{Continual pre-training (CPT) enables injecting domain-specific knowledge into large language models during the learning rate annealing phase. However, this compute-efficient paradigm forces practitioners to navigate a challenging optimization space: simultaneously choosing the injection fraction $\lambda$, the data mixture ratio $r$, and the re-warmup peak learning rate $\eta$. Because existing scaling laws have yet to comprehensively integrate and couple these interacting variables, they cannot reliably forecast the resulting trade-offs and final convergence outcomes across unseen injection configurations.
To bridge this gap, we introduce the Annealing-phase Domain Injection Scaling Law (\adislaw{}), a parametric framework that explicitly models late-stage distribution shifts as physical perturbations applied to the base pre-training trajectory.
\adislaw{} formalizes two opposing macroscopic behaviors: general-domain performance follows a linear forgetting-recovery process, whereas target-domain adaptation adheres to a power-law adaptation trend.
Across data-budget and model-scale extrapolation, \adislaw{} predicts target-domain trajectories with an average Spearman correlation of $0.951$ and forecasts tail losses with relative error below $5\%$.
We further show that \adislaw{} can predict optimal injection strategies at extrapolated scales: it ranks target-scale candidate policies with a mean Spearman correlation of $0.936$. By replacing blind grid search over $(\lambda, r, \eta)$ with a single fitted law, \adislaw{} offers a data-driven approach for strategy selection in annealing-phase domain injection.
}

\begin{document}
\makeanttitle

\section{Introduction}
\label{sec:intro}

Continual pre-training (CPT) on a domain-specific corpus is conventionally applied to fully
pre-trained large language models (LLMs)~\citep{gururangan2020dont}.
An alternative, compute-efficient paradigm is to inject domain data earlier---specifically
during the \emph{annealing phase} of the initial pre-training run, where the learning rate decays
rapidly toward zero. While this avoids the overhead of launching an independent post-training phase,
the dynamics of domain injection during a rapidly decaying schedule remain largely unexplored.
Consequently, practitioners lack principled guidance: this regime is governed by at least
three strongly coupled hyperparameters: the injection fraction $\lambda$ (the fraction of the total training budget allocated to CPT, dictating when injection begins), the data mixture
ratio $r$, and the re-warmup learning rate $\eta$ (which has been shown to be critical for overcoming optimization stagnation during continual pre-training \citep{gupta2023continual}). Without theoretical models, these
hyperparameters are usually selected by grid search at small scale and copied over to
larger runs, which is expensive and provides no guarantee that the chosen configuration
remains optimal at the target scale.

A predictive scaling law would remove the need for this grid search by directly forecasting
the loss trajectory of an unseen injection strategy at the target scale. Classical pre-training scaling
laws~\citep{kaplan2020scaling, hoffmann2022training} strictly govern static base trajectories
and cannot account for late-stage distribution shifts. While recent pioneering efforts have
attempted to model continual pre-training dynamics~\citep{que2024dcpt, wang2025learning},
they suffer from critical limitations when applied to the annealing regime. These frameworks often assume fixed learning rate schedules and rigid injection timings,
or they were not designed to explicitly model the interplay between the data mixture ratio $r$ and the re-warmup peak
learning rate $\eta$. Since loss dynamics is driven by the
interaction of all three variables $(\lambda, r, \eta)$, existing models do not naturally extend to provide a single closed-form
prediction across varying $(\lambda, r, \eta)$.

To bridge this gap, we introduce the \textbf{Annealing-phase Domain Injection Scaling Law} (\adislaw{}), a parametric framework that explicitly models late-stage distribution shifts not as isolated training segments, but as physical perturbations applied to the base pre-training trajectory. Through this framework, we formalize two opposing macroscopic behaviors during domain injection: general-domain performance follows a \emph{linear forgetting-recovery process} primarily governed by injection intensity and duration, whereas target-domain knowledge absorption adheres to a \emph{power-law adaptation trend} constrained by diminishing marginal returns. Crucially, \adislaw{} accurately forecasts loss dynamics and policy rankings of annealing-phase domain injection, and also generalizes to post-annealing injection setups.

\begin{figure*}[t]
  \centering
  \includegraphics[width=0.95\linewidth]{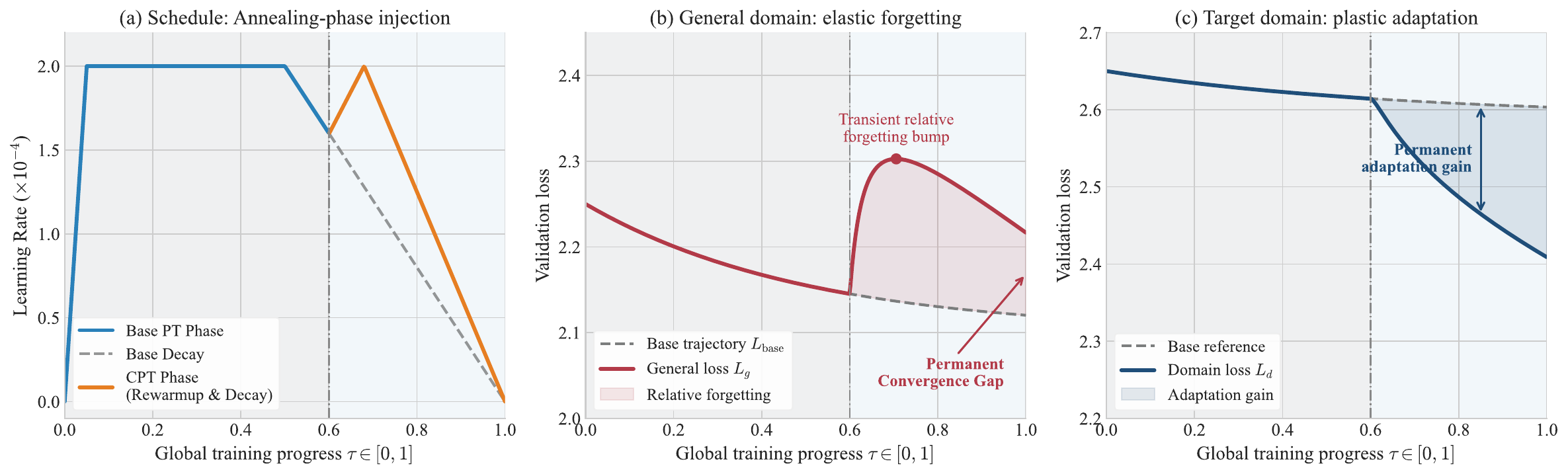}
  \caption{\textbf{Three-panel schematic illustrating learning schedules and loss perturbations.}
  Both the baseline and CPT trajectories show an overall decrease in loss as training progresses. \textbf{Background colors indicate different training stages: light gray for the pre-training (PT) phase and light blue for the continual pre-training (CPT) phase.}
  (a) A typical Learning Rate schedule, where CPT triggers a re-warmup $\eta$ during the annealing phase at global progress $(1-\lambda)$.
  (b) The general loss $L_g$ operates under a forgetting-recovery mechanism. It suffers an initial
  deficit relative to the baseline governed by the perturbation $\phi(aI - b\tau)$, followed by a partial
  recovery. Because the training budget ends at global progress $\tau=1$, a permanent Convergence Gap remains.
  (c) The target-domain loss $L_d$ exhibits plastic adaptation, monotonically diverging
  from its respective base reference to achieve a permanent performance gain via a saturating
  $r^{\mu}\tau^{\nu}$ power law.}
  \label{fig:concept_overview}
\end{figure*}

Our contributions are summarized as follows:
\begin{itemize}[nosep, leftmargin=*]
    \item \textbf{Parametric Framework for Domain Injection:} We propose \adislaw{}, the first phenomenological scaling law designed to model annealing-phase domain injection as a trajectory perturbation. By explicitly decoupling the base pre-training dynamics from the distribution shift (governed by injection intensity $I = r \frac{\eta}{\eta_0}$ and a generalized saturating gate $\phi$), our formulation provides a consistent prediction across arbitrarily coupled parameters without hyperparameter-specific refitting.
    \item \textbf{Zero-Shot Forecasting and Cross-Scale Extrapolation:} \adislaw{} demonstrates remarkable predictive robustness. Across a diverse space of unseen injection configurations $(\lambda, r, \eta)$, it forecasts full learning curves with both high rank correlations ($\rho > 0.90$) and remarkably low relative errors ($\varepsilon_{\text{rel}} < 5\%$), accurately capturing the overarching perturbation behaviors and the absolute magnitude of the final tail loss. Furthermore, it reliably extrapolates from small proxy runs to macro-scale budgets (from $25$B to $100$B tokens) and larger models (from $115$M to $1.67$B parameters), predicting the crucial end-of-training tail loss with relative errors ($\varepsilon_{\text{rel}}$) below $3\%$.
    \item \textbf{Decision-Oriented Policy Selection:} Moving beyond evaluating models purely as curve predictors, we establish \adislaw{} as a practical policy selector. By fitting the law at a cheap scale, it accurately forecasts the target-scale Pareto landscape, ranking hundreds of candidate injection policies with Spearman correlations up to $0.99$ and replacing costly empirical grid search with a predictive framework.
\end{itemize}

\section{Related work}
\label{sec:related_work}

\paragraph{Scaling Laws and Learning Rate Dynamics.}
Scaling laws characterize performance across model sizes, data budgets,
architectures, and training regimes~\citep{kaplan2020scaling,
hoffmann2022training, zhai2022scaling, clark2022unified,
hernandez2021scaling, abnar2022limits, muennighoff2023scaling,
caballero2023broken}. Learning rate (LR) schedules and batch
size also shape training dynamics~\citep{loshchilov2017sgdr, smith2018batch, hu2024minicpm}.
The LR-aware law of \citet{tissue2024annealing}, also known as Momentum
Law, models full loss trajectories through cumulative LR and annealing
effects and provides our base formulation. Multi-Power Law refines
loss curve prediction across LR schedules~\citep{luo2025multipower}. 
NCPL studies configuration-conditioned predictors supporting both final loss and loss curve prediction~\citep{zhang2026ncpl}.
Together, these works broaden scaling law prediction beyond model
size and token count to account for training configurations and
optimization dynamics.

\paragraph{Data Mixtures and Scheduling.}
BiMix jointly models the effects of domain proportions and data
volume on pretraining loss~\citep{ge2025bimix}. CAMEL captures
interactions between model capacity and mixture composition for
data optimization across model scales~\citep{li2026camel}, while
\citet{dai2026explaining} explain mixture-dependent losses through
capacity competition and noise reduction. These works address how data
mixture and scheduling shape training outcomes, but do not explicitly model how injection timing, mixture ratio, and re-warmup peak LR jointly shape both general and target domain loss trajectories during annealing. This joint trajectory prediction problem is the central focus of \adislaw{}.

\paragraph{Continual Pretraining.}
Continual Pretraining (CPT) adapts pretrained models to domain-specific
corpora~\citep{gururangan2020dont, ke2023continual}. The domain-specialization literature includes language models for
finance~\citep{wu2023bloomberggpt, yang2025fingpt},
code~\citep{roziere2024code}, and
biomedicine~\citep{bolton2024biomedlm}. Adaptation can degrade
general-domain performance~\citep{kirkpatrick2017overcoming,
wang2025forgetting}, motivating studies of representation
changes~\citep{ramasesh2021anatomy} and mitigation through
regularization and replay~\citep{zenke2017continual,
rolnick2019experience}. Our focus is on predicting the observable
general and target domain loss trajectories induced by domain
injection during annealing.

\paragraph{Predictive Laws for CPT.}
D-CPT predicts general and domain-specific endpoint losses as
functions of model size, data size, and mixture
ratio~\citep{que2024dcpt}. \citet{liew2026reusing} model how the
benefits of second-stage training depend on the amount of prior
pretraining, capturing saturation when reusing overtrained models.
At the trajectory level, CPT Law~\citep{wang2025learning} combines an
LR-dependent base trajectory with a saturating distribution shift
term and includes extensions for model size and replay ratio. 
\adislaw{} jointly conditions general and domain predictions on model scale,  injection timing $\lambda$, mixture ratio $r$, and re-warmup LR $\eta$, with the aim of selecting policies at larger model and data scales.
\section{Methodology}
\label{sec:method}

We formulate the loss trajectory of a domain-injection run (whether during the annealing phase or as a traditional post-training step) as the sum of
a base trajectory $L_{\text{base}}$ and a bounded perturbation gated by a saturating
activation. We first state our notation and modelling assumptions, then write down the
proposed scaling law, and finally interpret its qualitative behaviour. We treat the law
as phenomenological: it is motivated by an elasto-plastic analogy and a small set of
modelling assumptions, and is justified empirically in Section~\ref{sec:experiments}.

\subsection{Setup and Notation}
\label{subsec:method_setup}

We consider a CPT run defined by: model parameter count $N$; total token budget $D$ for
the pre-training schedule; learning-rate (LR) schedule $\eta_t$ over training steps
$t = 1, \ldots, T$; injection fraction $\lambda \in (0, 1]$, defined as the fraction of the total training budget assigned to the domain-injection CPT phase; mixture ratio $r \in (0,1]$ of
domain-vs.-general data after injection; and re-warmup peak learning rate $\eta$ at the
moment of injection (relative to a reference $\eta_0$).
We use cumulative learning quantities to characterize training progress, following~\citet{tissue2024annealing}:
\begin{align}
S_1 &= \sum_{i=1}^{t} \eta_i, \quad S_1^{\text{cpt}} = \sum_{i=(1-\lambda)T}^{t} \eta_i, \nonumber \\
S_2^{\text{pt}} &= \sum_{i=1}^{\min(t, (1-\lambda)T)} \sum_{k=1}^i (\eta_{k-1} - \eta_k) \gamma^{i-k}, \nonumber \\
S_2^{\text{cpt}} &= \sum_{i=(1-\lambda)T}^{t} \sum_{k=(1-\lambda)T}^i (\eta_{k-1} - \eta_k) \gamma^{i-k}.
\label{eq:S_quantities}
\end{align}
Here $S_2^{\text{pt}}$ and $S_2^{\text{cpt}}$ separate the contributions from the
pre-injection and post-injection portions of the schedule using an exponentially
weighted moving average kernel with a decay factor $\gamma$ (typically set to $0.999$), consistent with~\citet{tissue2024annealing}. We further define a
global normalized training progress variable $\tau = t/T \in [0,1]$, which includes both
the base pre-training portion and the post-injection CPT portion. Since $\lambda$ is the injection fraction, injection begins at
global progress $\tau = 1 - \lambda$, and training ends at $\tau = 1$. In the following, we show that the post-injection quantity $S_1^{\text{cpt}}$ is responsible for switching on the distribution shift, while $\tau$ tracks where that shift occurs within the full training trajectory.

\subsection{Quantifying Distribution Shift in Domain Injection}
\label{subsec:method_shift}

When injecting domain data during the annealing phase, the underlying pre-training distribution shifts drastically, perturbing the system from its predictable base trajectory. Following~\citet{tissue2024annealing}, we independently model the unperturbed trajectory $L_{\text{base}}$ using the cumulative learning rate:
\begin{equation}
\begin{aligned}
&L_{\text{base}}(N, S_1, S_2^{\text{pt}}, S_2^{\text{cpt}}) \\
&\quad = \frac{A}{N^{\alpha}} + \frac{B}{S_1^{\beta}}
    - C_1 \, S_2^{\text{pt}} - C_2 \, S_2^{\text{cpt}} + L_{\infty}.
\end{aligned}
    \label{eq:base_loss}
\end{equation}
Prior CPT scaling law work does not fully couple the interacting drivers of this shift: when the mixture ratio $r$, injection fraction $\lambda$, and active learning rate $\eta$ change together, their transient effect cannot be reduced to a static offset. We therefore propose that the actual impact force of domain data depends synergistically on both the sheer ratio of domain data $r \in (0,1]$ and the prevailing energy level of the target LLM---its active learning rate $\eta$. We define this universal perturbation strength as the \emph{Injection Intensity} $I$:
\begin{equation}
I \;=\; r \cdot \frac{\eta}{\eta_0},
\label{eq:injection_intensity}
\end{equation}
normalized to a reference learning rate $\eta_0$. The system's response to this intensity is neither instantaneous nor purely linear. Drawing from activation phenomenologies, the trajectory perturbation requires a cumulative warmup duration to fully saturate. We model this via a \emph{generalized saturating gate} $\phi$:
\begin{equation}
\phi(S_1^{\text{cpt}}) \;=\; 1 - \bigl(1 + E \cdot S_1^{\text{cpt}}\bigr)^{-\beta_{\phi}},
\label{eq:phi_modifier}
\end{equation}
where $S_1^{\text{cpt}}$ represents the cumulative learning momentum acquired exclusively since the domain-injection moment. The factor $\phi \in [0, 1]$ provides a continuous bridging operator: at $S_1^{\text{cpt}} = 0$, $\phi = 0$ producing no shift; as the cumulative learning rate $S_1^{\text{cpt}} \rightarrow \infty$, the shift becomes fully active ($\phi \rightarrow 1$). The coefficient $E>0$ sets the LR-mass scale at which the shift becomes visible, while $\beta_{\phi}>0$ controls the curvature of the saturation (note that when $\beta_{\phi}=1$, it degenerates into a Michaelis--Menten-like normalized form $x/(K+x)$); the subscript distinguishes it from the base-trajectory exponent $\beta$ in Eq.~\eqref{eq:base_loss}.

\subsection{Linear Forgetting Dynamics of General Knowledge}
\label{subsec:method_general}

When integrating the activation multiplier $\phi$, we must account for the primary destructive cost to the model's foundational base: catastrophic forgetting of general capabilities. Existing hypotheses conjecture a static degradation or assume an insurmountable dependency between forgetting and specific model capacities. Instead, we mathematically formalize the deviation of general loss, $\Delta L_g$, as a competitive linear dynamic between the destructive power of the injection intensity ($a \cdot I$) and the temporal elastic self-recovery of the model acting across global training progress $\tau$:
\begin{equation}
\begin{aligned}
&L_g(N, S_1, S_2^{\text{pt}}, S_2^{\text{cpt}}, \tau, S_1^{\text{cpt}}, I) \\
&\quad = L_{\text{base}} \;+\; \phi(S_1^{\text{cpt}}) \cdot \bigl(\,\underbrace{a \cdot I}_{\text{Destruction}} \;-\; \underbrace{b \cdot \tau}_{\text{Recovery}}\,\bigr).
\end{aligned}
\label{eq:general_loss}
\end{equation}
Through the rigorous decoupling in Equation~\ref{eq:general_loss}, \adislaw{} demonstrates that general domain loss evolution can be structurally decoupled from the base trajectory, rendering our phenomenological parameters transferable across different model scales.

This formulation yields a non-monotonic $L_g$ after injection: near $1-\lambda$, the destruction term $\phi \cdot aI$ dominates, spiking the loss. At larger global progress $\tau$, the recovery term $-\phi \cdot b\tau$ overtakes it. The observed peak of the full loss occurs where the perturbation's upward slope exactly balances the base trajectory's descent (detailed in Appendix~\ref{app:bump_peak_derivation}).

Beyond the initial disruption peak, the recovery term $-\phi \cdot b\tau$ gradually reduces the general loss perturbation. However, because the strictly bounded training budget terminates optimization precisely at $\tau=1$, the compute budget is exhausted before the model can fully reconverge to its unperturbed baseline. Evaluating this deficit at the end of training yields a permanent \textit{Convergence Gap} $\Delta L_{\text{gap}}$. This budget-limited decomposition simplifies the learning dynamics into a lightweight, predictive relationship enabling \adislaw{} to accurately forecast the trade-offs of late-stage domain injection.

\subsection{Power-Law Scaling in Domain Adaptation}
\label{subsec:method_domain}

Conversely, the model does not acquire specialized domain knowledge in a linear fashion. Large language models absorbing vertical domain concepts exhibit \emph{diminishing marginal returns}; doubling the domain ratio $r$ or extending the normalized time $\tau$ results computationally in diminishing efficiency returns. Unlike the linear interplay of the general loss, we map the trajectory of the newly injected domain loss $L_d$ via a power-law adaptation scaling format:
\begin{equation}
\begin{aligned}
&L_d(N, S_1, S_2^{\text{pt}}, S_2^{\text{cpt}}, \tau, S_1^{\text{cpt}}, r) \\
&\quad = L_{\text{base}} \;-\; \phi(S_1^{\text{cpt}}) \cdot \Psi \cdot r^{\mu} \cdot \tau^{\nu}, \\
&\qquad \text{where } \mu, \nu \in (0,1].
\end{aligned}
\label{eq:domain_loss}
\end{equation}
Here, the exponentiated terms $\mu$ and $\nu$ constrain the maximum rate of continuous knowledge absorption. Our integrated \adislaw{} formulation streamlines the prior practice of fitting separate parameters for distinct combinations of domain ratio and learning rates, providing a single, generalized equation capable of modeling diverse annealing-phase dataset compositions.

Equation~\ref{eq:domain_loss} is monotonically decreasing and implies that additional post-injection training progress yields diminishing returns on the domain loss. We motivate this phenomenological form by a strain-hardening analogy: the gradient field becomes locally stiffer as more domain mass is absorbed, shrinking the marginal loss drop. We present a stylized ODE consistent with this picture in Appendix~\ref{app:power_law_derivation}.

\subsection{Cross-Scale Transferability and Boundary Limits}
\label{subsec:method_limits}

\paragraph{Scale transferability.}
The perturbation $\Delta L$ does not contain $N$ explicitly in a multiplicative factor. Empirically we find that most fitted parameters $\theta = \{a, b, \Psi, \mu, \nu, E, \beta_{\phi}\}$ transfer robustly across $N \in \{115\text{M}, 366\text{M}, 895\text{M}, 1.67\text{B}\}$, though the ratio $a/b$ systematically decays as model capacity grows. Nevertheless, this parameter transferability ensures that fitting at small scales can zero-shot predict tail outcomes at larger scale. Furthermore, Equation~\ref{eq:general_loss} does not utilize an explicit scale dilution term $1/N^{\gamma}$; we validate that this factor remains empirically unnecessary within our tested scale range in Section~\ref{subsec:exp_ablation}.

\paragraph{Limits and failure modes.}
We expect \adislaw{} to be highly accurate when the perturbation is bounded relative to the base trajectory ($\phi \cdot aI$ small compared with $L_{\text{base}}$), the mixture ratio $r$ stays in the moderate range explored at fitting time, and the injection target is broadly in-distribution with the pre-training corpus. \adislaw{} may fail under: (i)~extreme intensities $aI \gg b$, where the linear forgetting term predicts an unbounded peak; (ii)~late-decay regimes where $S_1^{\text{cpt}}$ is too small for $\phi$ to saturate before training ends; or (iii)~heavily out-of-distribution target corpora. 

\section{Experiments}
\label{sec:experiments}

We design our empirical evaluation to rigorously test \adislaw{} moving from
full-trajectory generalization through decision-making optimization, culminating in
mechanistic and structural stress tests:
\begin{enumerate}[nosep, leftmargin=*]
    \item \textbf{Generalization via leave-one-out cross-validation(LOO-CV)}: Can a single parameterization predict continuous loss contours for unseen injection policies across diverse model and data scales?
    \item \textbf{Cross-Scale Extrapolation}: Can the law, fitted on proxy regimes, reliably forecast complete training trajectories and terminal losses at target macro-scales?
    \item \textbf{Decision-Oriented Strategy Selection}: Can these proxy predictors act as optimal policy selectors---successfully ranking pairwise choices and revealing Pareto frontiers?
    \item \textbf{Mechanistic Ablations}: Which explicit architectural constraints (e.g., the saturation gate $\phi$, dose intensity $I$) are structurally required to prevent predictive collapse?
    \item \textbf{Extension to Post-Annealing Injection}: Does the underlying perturbation geometry naturally generalize to continual pre-training launched strictly \emph{after} base annealing concludes?\footnote{Due to space constraints, investigations into Post-Annealing Domain Injection (addressing Question 5) are fully detailed in Appendix~\ref{app:exp_traditional_cpt}.}
\end{enumerate}

\subsection{Experimental Setup}
\label{subsec:exp_setup}

\textbf{Models and Pre-training Framework.} We pre-train decoder-only SmolLM3 architectures~\citep{bakouch2025smollm3} across four parameter scales ($N \in \{115\text{M}, 366\text{M}, 895\text{M}, 1.67\text{B}\}$) using the FineWeb-Edu~\citep{penedo2024fineweb} base corpus. Training adheres to a Warmup-Stable-Decay (WSD) scheduling strategy across data budgets ranging from 25B to 100B tokens. Fully detailed hyperparameters and configurations are provided in Appendix~\ref{app:extended_empirical_setup}.

\textbf{Domain Injection Configurations.} We inject data from four orthogonal domains: Mathematics (InfiMM-WebMath-40B~\citep{han2024infimm}), Code (StackEdu~\citep{allal2025smollm2}), BioMedicine (Biomed-Enriched~\citep{touchent2025biomed}) and Finance (constructed from internal financial corpus). During the decay phase, sweeping injection fractions ($\lambda$), mixture ratios ($r$), and re-warmup peak learning rates ($\eta$) yields hundreds of structural combinations per domain to rigorously stress-test the scaling law.

\textbf{Evaluation Protocols and Metrics.} The predictive power of \adislaw{} is evaluated using four stringent held-out protocols. For in-distribution interpolation, we use data-budget and model-scale leave-one-out cross-validation (\textbf{D-LOO} and \textbf{M-LOO}). For zero-shot extrapolation, we use target-scale predictions trained strictly on cheaper proxy models: \textbf{D-Up} (predicting 100B token runs using $\le 50$B data) and \textbf{M-Up} (predicting 1.67B models using $\le 895$M model fits). We compare against the baseline CPT Scaling Law~\citep{wang2025learning} utilizing two key metric dimensions:
(i)~\textbf{Spearman Rank Correlation ($\rho$):} Evaluates whether the predicted trajectory preserves the correct geometric ordering.
(ii)~\textbf{Relative Error ($\varepsilon_{\text{rel}}$):} Measures the absolute trajectory calibration percentage.\footnote{We avoid $R^2$ because general loss fluctuates within exceptionally narrow quantitative bounds during continual pre-training; $R^2$ fails to objectively reflect fitting quality on microscopic amplitude scales~\citep{Kvlseth1985CautionaryNA, Spiess2010AnEO}.}

\subsection{Leave-One-Out Generalization}
\label{subsec:loo_cv}

\begin{figure*}[t]
  \centering
  \includegraphics[width=\linewidth]{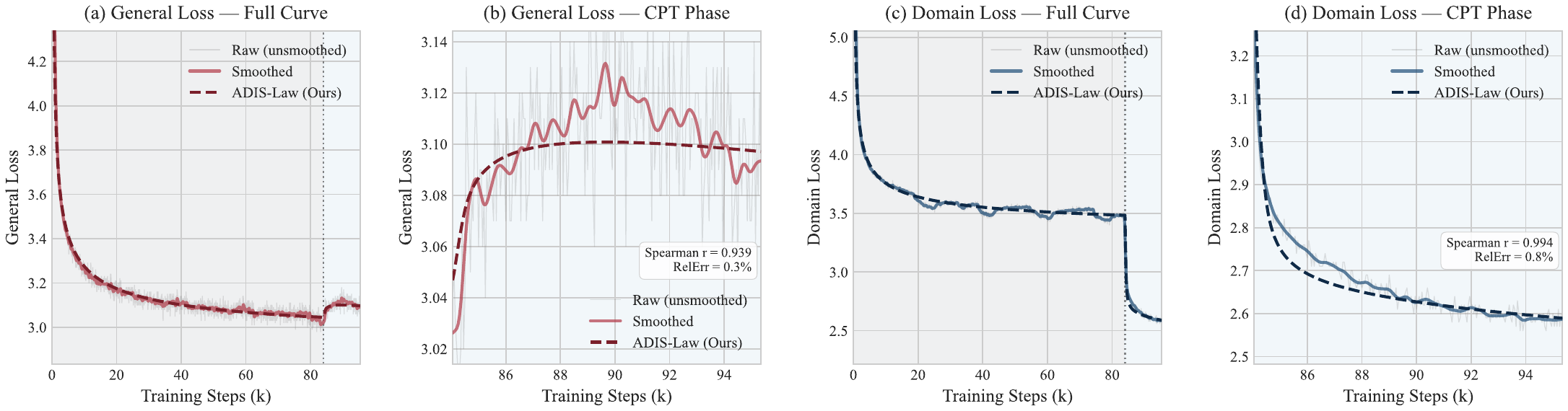}
  \caption{\textbf{\adislaw{} fit on a representative experiment} (\texttt{BioMed}, $N=115$M, $D=50$B, $r=0.80$, $\lambda=0.12$). \textbf{Solid curves}: observed loss (Gaussian-smoothed, $\sigma=2$); \textbf{dashed curves}: \adislaw{} prediction. \textbf{Background colors} represent different training stages: light gray for the pre-training (PT) phase, and light blue for the continual pre-training (CPT) phase. \textbf{(a)} General loss (\textbf{red tones}), full training curve with PT$\to$CPT transition marked. \textbf{(b)} General loss CPT-phase zoom, annotated with Spearman $\rho$ and RelErr. \textbf{(c--d)} Corresponding panels for domain loss (\textbf{blue tones}). The tight overlay across both loss types and both training phases confirms that the functional form of Eqs.~\eqref{eq:general_loss}--\eqref{eq:domain_loss} captures the underlying loss dynamics at the individual-experiment level, complementing the aggregate LOO-CV metrics below.}
  \label{fig:fit_curve}
\end{figure*}

We evaluate generalization to unseen $(\lambda, r, \eta)$ configurations using Data-budget (D-LOO) and Model-scale (M-LOO) leave-one-out protocols. As visually demonstrated in Figure~\ref{fig:fit_curve}, \adislaw{} precisely tracks individual trajectory dynamics. Furthermore, the base formulation achieves near-perfect fidelity on the PT-phase loss ($\rho=0.98$, RelErr $<1.2\%$), confirming its robust capacity scaling without re-parameterization.

\paragraph{CPT-phase generalization.} Table~\ref{tab:loo_cv} summarizes CPT-phase held-out performance across M-LOO and D-LOO tests. Many existing scaling laws mentioned in Section~\ref{sec:related_work} address only subsets of our prediction problem, which requires predicting both general and target domain loss trajectories across varying scales and $(\lambda, r, \eta)$. 
Thus, rather than presenting non-equivalent numerical comparisons, we compare \adislaw{} against the published \textbf{CPT Law}~\citep{wang2025learning} and its ratio-aware extension (\textbf{$+$ Ratio}), two closely related CPT formulations that allow direct comparison.

\begin{table*}[t]
\centering
\caption{CPT-phase leave-one-out generalization. Each cell reports Spearman $\rho$ $\uparrow$ and RelErr\% $\downarrow$ averaged over $4$ domains. 
D-LOO and M-LOO perform LOO-CV across data budgets at $N=115$M and model scales at $D=50$B, respectively.}
\label{tab:loo_cv}
\small
\begin{tabular}{lcccc}
\toprule
& \multicolumn{2}{c}{\textbf{D-LOO}} & \multicolumn{2}{c}{\textbf{M-LOO}} \\
\textbf{Method} & Gen.\ $\rho$$\uparrow$ / Err\%$\downarrow$ & Dom.\ $\rho$$\uparrow$ / Err\%$\downarrow$ & Gen.\ $\rho$$\uparrow$ / Err\%$\downarrow$ & Dom.\ $\rho$$\uparrow$ / Err\%$\downarrow$ \\
\midrule
CPT Law       & 0.500\,/\,1.51\% & 0.545\,/\,47.63\% & 0.674\,/\,11.20\% & 0.785\,/\,48.50\% \\
$+$ Ratio     & 0.524\,/\,1.76\% & 0.775\,/\,34.06\% & -- & -- \\
\midrule
\textbf{\adislaw{} (ours)} & \textbf{0.913}\,/\,\textbf{0.56\%} & \textbf{0.965}\,/\,\textbf{2.75\%} & \textbf{0.924}\,/\,\textbf{1.78\%} & \textbf{0.966}\,/\,\textbf{2.47\%} \\
\bottomrule
\end{tabular}
\end{table*}

\adislaw{} drastically outperforms existing baselines on both objectives. On general loss, it elevates Spearman $\rho$ from $0.50$--$0.67$ to over $0.91$, driven by the linear forgetting-recovery mechanism term $\phi \cdot (aI - b\tau)$ that explicitly responds to varying injection intensities $I=r\cdot\eta/\eta_0$. On the target-domain loss, \adislaw{} achieves $\rho \approx 0.96$ and limits relative error to under $3\%$ (compared to $>34\%$ for the $+$ Ratio baseline). Unlike the baselines, our geometric formulation correctly models the diminishing marginal returns of domain knowledge absorption via the generalized saturation gate $\phi$ and the scalable power-law parameterization $r^{\mu}\tau^{\nu}$.

\subsection{Cross-Scale Extrapolation and Pairwise Strategy Ranking}
\label{subsec:exp_extrapolation}

Whereas LOO-CV tests generalization at observed scales, a practical scaling law must forecast the loss trajectories of larger runs using only smaller, cheaper proxy runs. We evaluate this through two zero-shot extrapolation protocols: \textbf{D-Up} (fits on $D=25$B/50B at $N=115$M to predict $100$B) and \textbf{M-Up} (fits on $N \le 895$M at $D=50$B to predict $1.67$B). Neither target scale is seen during fitting.

Table~\ref{tab:extrapol_and_pairwise} demonstrates that \adislaw{} retains strong predictive accuracy across these vast inference gaps (extended visualizations are deferred to Appendix~\ref{sec:appx_extrapolation_details}). For D-Up, the law achieves an average Gen.\ $\rho=0.913$ and Dom.\ $\rho=0.945$, with a mere $2.78\%$ average relative error in the target domain. For the M-Up protocol, Dom.\ $\rho$ improves to $0.956$. This confirms that the parameterization of the domain-adaptation terms in Eqs.~\eqref{eq:general_loss}--\eqref{eq:domain_loss} transfers smoothly across scales.
We further assess fitting stability across optimizer initializations and report configuration-level bootstrap confidence intervals for D-Up and M-Up in Appendix~\ref{app:fitting_uncertainty}.

\begin{table*}[t]
\centering
\caption{Cross-scale extrapolation and pairwise decision ranking (averaged across domains). Full-trajectory prediction captures the shape of the CPT phase; Pairwise Final-Loss relates to selecting the better injection strategy of the held-out $D = 100\text{B}, N = 1.67\text{B}$ setting. See Appendix~\ref{sec:appx_extrapolation_details} for expanded general-loss visualizations.}
\label{tab:extrapol_and_pairwise}
\small
\begin{tabular}{l cccc cccc}
\toprule
& \multicolumn{4}{c}{\textbf{Full-Trajectory Extrapolation}} & \multicolumn{4}{c}{\textbf{Pairwise Final-Loss Rank}} \\
\cmidrule(lr){2-5} \cmidrule(lr){6-9}
& \multicolumn{2}{c}{\textbf{D-Up}} & \multicolumn{2}{c}{\textbf{M-Up}} & \multicolumn{2}{c}{\textbf{D-Up}} & \multicolumn{2}{c}{\textbf{M-Up}} \\
\cmidrule(lr){2-3} \cmidrule(lr){4-5} \cmidrule(lr){6-7} \cmidrule(lr){8-9}
\textbf{Metric Type} & \textbf{$\rho$ $\uparrow$} & \textbf{Err\% $\downarrow$} & \textbf{$\rho$ $\uparrow$} & \textbf{Err\% $\downarrow$} & \textbf{Acc $\uparrow$} & \textbf{NDCG $\uparrow$} & \textbf{Acc $\uparrow$} & \textbf{NDCG $\uparrow$} \\
\midrule
General Loss & 0.913 & 0.73\% & 0.904 & 0.83\% & 0.857 & 0.961 & 0.810 & 0.954 \\
Domain Loss  & 0.945 & 2.78\% & 0.956 & 4.31\% & 0.881 & 0.991 & 0.952 & 0.989 \\
\bottomrule
\end{tabular}
\end{table*}

\begin{figure*}[t]
  \centering
  \includegraphics[width=0.92\linewidth]{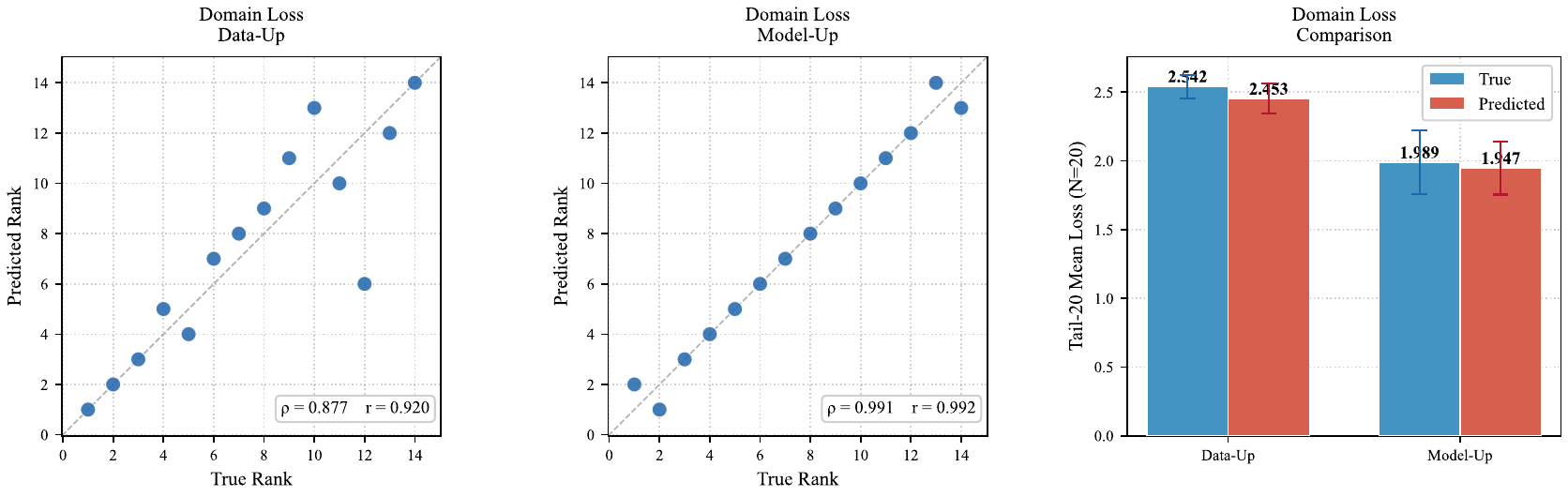}
  \caption{\textbf{Final-loss prediction under upward extrapolation.}
  \textbf{Scatter panels (left and center):} per-experiment true vs.\ predicted
  domain rank for D-Up (left) and M-Up (center).
  Points represent experiments from \texttt{Finance} and \texttt{BioMed}, annotated with Spearman $\rho$ and Pearson $r$.
  \textbf{Bar panels (right):} mean tail-20 domain loss across all held-out strategies, with $\pm 1$ std error bars.
  A comprehensive visualization including general loss predictions is provided in Appendix~\ref{sec:appx_extrapolation_details}.}
  \label{fig:final_loss}
\end{figure*}

\paragraph{Pairwise Decision Forecasting.}
The ultimate goal in domain continual pre-training is to identify optimal hyperparameters without training them. We therefore evaluate \adislaw{} as a \emph{decision maker}. For any pair of unseen injection strategies, we use the predicted final loss to select the superior configuration. Figure~\ref{fig:final_loss} shows how predicted rankings closely mirror actual rankings. Quantitatively, as shown in Table~\ref{tab:extrapol_and_pairwise}, the law achieves up to $95.2\%$ Pairwise Accuracy and $0.991$ NDCG at selecting strategies that achieve the lowest final target-domain loss, while accurately ranking strategies based on general knowledge preservation (Accuracy $\ge 81.0\%$, NDCG $\ge 0.954$). By reliably gauging unseen strategy superiority, our framework can systematically extract optimal Pareto frontiers.

\subsection{Finding the Optimal Domain Injection Strategy}
\label{subsec:exp_pareto}

While pairwise accuracy evaluates binary choices, a predictive law's ultimate utility lies in searching a dense strategy space for the Pareto-optimal frontier \emph{before} executing target-scale runs. Using \adislaw{} fitted exclusively on proxy scales, we scored a grid of $486$ synthetic injection policies on \texttt{BioMed} against an \emph{oracle} fitted directly on the target scale (100B for D-Up, 1.67B for M-Up).

\begin{figure*}[t]
  \centering
  \includegraphics[width=0.98\linewidth]{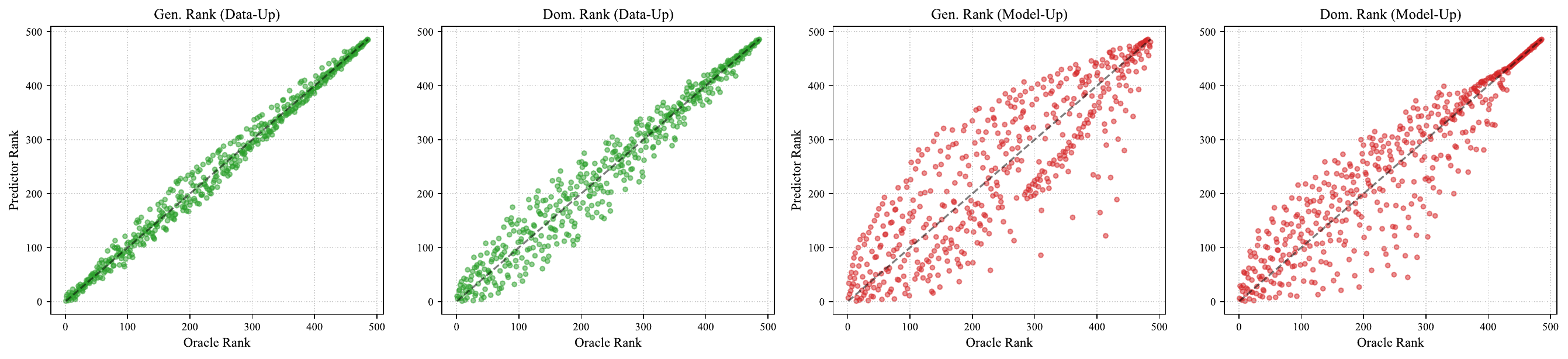}
  \caption{\textbf{Predicted vs.\ oracle rank across 486 synthetic policies on \texttt{BioMed}.} Points cluster strongly around the ideal diagonal under D-Up; M-Up general loss ranking exhibits expected scatter, but domain ranking remains tightly correlated.}
  \label{fig:pareto_scatter}
\end{figure*}

\begin{figure*}[t]
  \centering
  \includegraphics[width=0.84\linewidth]{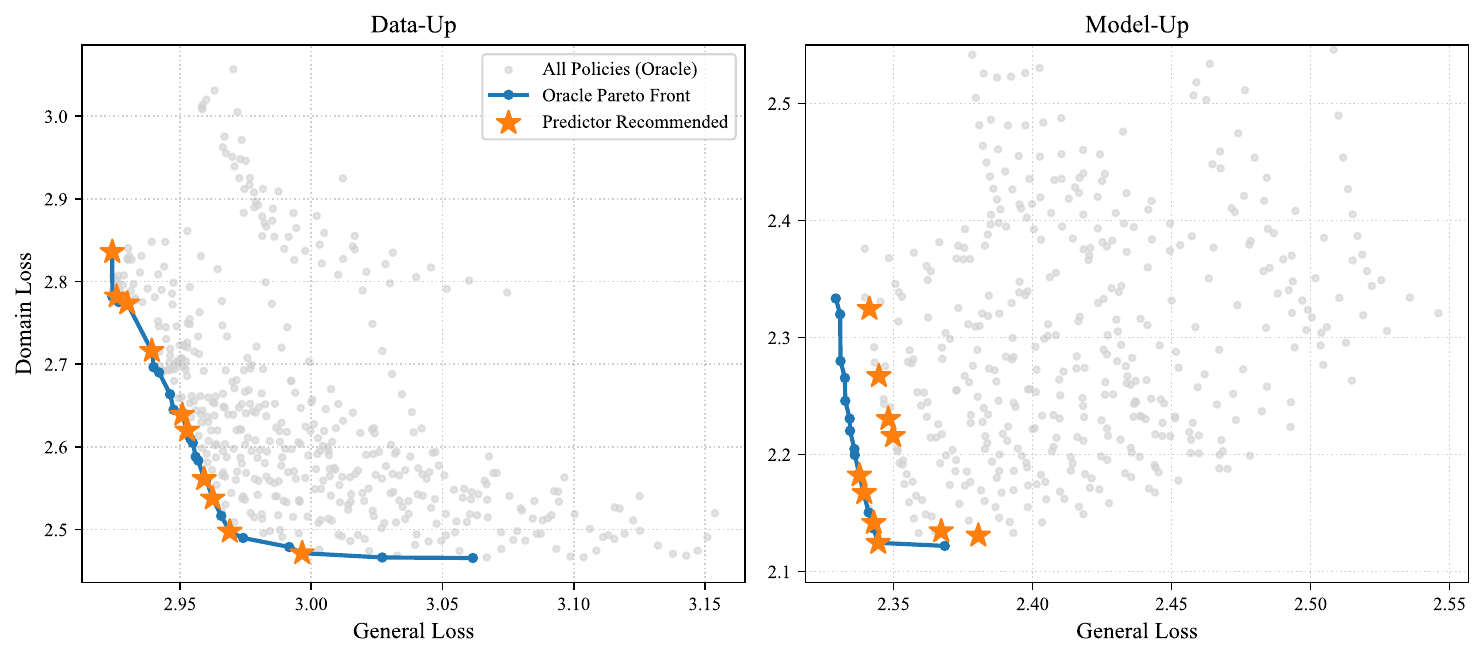}
  \caption{\textbf{Pareto frontier alignment.} The predictor-recommended strategies (orange stars) lie close to the true oracle frontier (blue line). This suggests that the predictor can identify strategies with near-optimal trade-offs between general and domain loss, as evaluated by the target-scale oracle.}
  \label{fig:pareto_front}
\end{figure*}

Figure~\ref{fig:pareto_scatter} demonstrates that the predicted global rankings tightly correlate with the target-scale oracle. Crucially, even where global rank correlation slightly degrades (e.g., General Loss under M-Up), the predicted \emph{Pareto frontier} geometrically matches the oracle's frontier with a Chamfer distance strictly below $0.06$ (Figure~\ref{fig:pareto_front}). The result shows that the proxy-fitted law has the capability to select near-perfect hyperparameter configurations $(\lambda, r, \eta)$ at scale without prior training.

\paragraph{Actionable Hyperparameter Guidance and $\varepsilon$-constraint.}
To single out a strategy from the Pareto front, first we define $\varepsilon$ as the tolerance degree of general-loss degradation ($L_g \leq L_g^{\min}(1 + \varepsilon)$). We apply this $\varepsilon$-constraint scalarization to both frontiers ($\varepsilon \in [0.001, 0.20]$). Across all tolerances and scalarization scales, the proxy predictor identifies the most critical parameter vector—specifically selecting target-domain injection ratio $r \approx 0.90$ identically to the oracle. 
The mean discrepancies between proxy- and oracle-selected configurations are proved to be close. Detailed comparisons are provided in Appendix~\ref{sec:appx_pareto_details}.
In short, \adislaw{} directly supplies mathematically robust, production-ready continual pre-training configurations. To verify that these predictive capabilities reliably transfer across different domains, we additionally supply the corresponding Pareto analysis on the \texttt{Finance} domain in Appendix~\ref{appx:pareto_finance}.

\subsection{Mechanistic Ablation: Scale Transferability}
\label{subsec:exp_ablation}

We conduct ablation studies to assess how individual components contribute to the predictive performance of \adislaw{}. The necessity of the generalized saturating gate and dose-coupled absorption is detailed in Appendix~\ref{sec:appx_ablations}; here we focus on cross-scale transferability.

To test if the perturbation magnitude depends heavily on model size, we introduce a $1/N^{\gamma}$ multiplicative factor to both the forgetting and absorption terms ($+$ScaleDilution). The configuration fundamentally rejects the inclusion of parameter count $N$ within our tested constraints: the fitted exponent $\gamma$ converges to near zero ($\approx 0.001$). As shown in Table~\ref{tab:ablation_scale}, this variant yields negligible metric changes ($|\Delta\rho| \le 0.002$) relative to the base law.

\begin{table*}[t]
\centering
\caption{Scale-dilution ablation averaged across all domains and protocols.}
\label{tab:ablation_scale}
\small
\begin{tabular}{l ccc ccc}
\toprule
\textbf{Variant}
& \multicolumn{3}{c}{\textbf{General Loss}}
& \multicolumn{3}{c}{\textbf{Domain Loss}} \\
& $\rho\uparrow$ & Err\%$\downarrow$ & $\Delta\rho$
& $\rho\uparrow$ & Err\%$\downarrow$ & $\Delta\rho$ \\
\midrule
Ours Full
& 0.911 & 0.85\% & ---
& 0.954 & 5.23\% & --- \\
$+$ScaleDilution
& 0.913 & 0.89\% & $+0.002$
& 0.956 & 5.25\% & $+0.002$ \\
\bottomrule
\end{tabular}
\end{table*}

This confirms that an explicit multiplicative scale dilution $1/N^{\gamma}$ factor is unnecessary within the tested scale range. This empirical property represents a practical foundation of \adislaw{}'s cross-scale transferability---it explains why injection hyperparameters and strategy rankings optimized at surrogate scales ($115$M parameters) reliably preserve their ordering when applied to our larger target architectures ($1.67$B parameters).

\section{Conclusion and limitations}
\label{sec:conclusion}

We presented \adislaw{}, a phenomenological scaling law modeling the loss trajectory of an LLM under annealing-phase domain injection. Using a base trajectory and a bounded, generalized saturating gate perturbation parameterized by an injection intensity ($I = r \frac{\eta}{\eta_0}$), the law characterizes the asymmetric dynamics of adaptation: a linear forgetting-recovery mechanism for general capabilities, and a saturating power-law mechanism for domain acquisition. With seven parameters per domain, it extrapolates zero-shot to $100$B-token budgets and $1.67$B parameters, supporting policy ranking and target-scale parameter decision making.

\textbf{Limitations and Future Work.}
\adislaw{} is a phenomenological predictive law. Limitations include:
(i) Evaluation covers models with up to $1.67$B parameters and training budget up to $100$B tokens; behavior at substantially larger scale, such as trillions of parameters or tokens, remains unexplored.
(ii) The linear forgetting term $aI$ assumes standard intensities; in extreme regimes ($aI \gg b$), an unbounded peak is predicted unless structurally capped.
(iii) Underestimation of transient loss peaks: When extrapolating to larger scales, \adislaw{} accurately predicts final loss but may underestimate the transient increase of general-domain loss following injection.
The more fundamental principle underlying this transient bump requires further exploration.

\FloatBarrier
\bibliographystyle{unsrtnat_short}
\bibliography{references}

\onecolumn
\appendix
\section{Elasto-plastic motivation}
\label{app:elasto_plastic}

We motivate the asymmetric general/domain forms of \adislaw{} via an elasto-plastic
analogy in parameter space. We treat this as motivation, not as a structural proof from
the dynamics of a neural network; the law's empirical justification is the ablation in
Section~\ref{subsec:exp_ablation}.

When domain data is injected during the annealing phase, at global progress
$1-\lambda = t_{\text{inj}}/T$ (where $t_{\text{inj}}$ is the injection step), the parameters experience a perturbation whose amplitude scales with the
injection intensity $I = r \frac{\eta}{\eta_0}$.
We split the response into two qualitatively different components.
\textbf{Elastic component (general loss).} The pre-trained representations sit in wide,
flat minima. A bounded perturbation displaces the parameters but the optimization
dynamics exert a restorative pull as global training progress advances after injection,
so the general loss first rises and then recovers. We model this as a linear
displacement--recovery dynamic, $\phi \cdot (aI - b\tau)$, where $\tau$ is the global
normalized progress, which produces the observed bump.
\textbf{Plastic component (domain loss).} The network simultaneously acquires target-domain
statistics. The acquired information is retained, and (by analogy with strain hardening
in metallurgy) further acquisition becomes harder as more domain mass is absorbed. We
model this as a saturating power law $\phi \cdot \Psi r^{\mu} \tau^{\nu}$ with $\nu \in
(0,1]$, which is monotonically decreasing in $\tau$.

We emphasize that this analogy is local---it describes a bounded perturbation around the
base trajectory, not a global theory of LLM dynamics. The two derivations below should be
read as ``consistency derivations under stylized assumptions'' that are designed to
recover our functional form, not as structural proofs.

\section{Bump-peak derivation}
\label{app:bump_peak_derivation}

The main text defines $\tau$ as global training progress, with domain injection beginning
at $1-\lambda = t_{\text{inj}}/T$. The observed bump peak is the maximum of the \emph{full} general loss
$L_g=L_{\text{base}}+\Delta L_g$, not merely the maximum of the perturbation
$\Delta L_g$. This distinction matters because $L_{\text{base}}$ is still improving
during annealing and therefore contributes a negative slope. Let
\begin{equation}
\Delta L_g(\tau) \;=\; \phi(\tau)\,\bigl(a I - b\,\tau\bigr),
\qquad
g_{\text{base}}(\tau) \;\equiv\; -\frac{\mathrm{d}L_{\text{base}}}{\mathrm{d}\tau} \;\geq\; 0.
\label{eq:appendix_dLg_full}
\end{equation}
where $\phi(\tau)\equiv\phi(S_1^{\text{cpt}}(\tau))$ is zero before injection and then
increases with the post-injection LR mass.
The actual peak $\tau_{\text{peak}}$ satisfies
\begin{equation}
\frac{\mathrm{d}L_g}{\mathrm{d}\tau} = 0
\quad\Longleftrightarrow\quad
\phi'(\tau)\bigl(aI-b\tau\bigr) - b\phi(\tau)
\;=\; g_{\text{base}}(\tau).
\label{eq:appendix_full_peak_condition}
\end{equation}
Thus the peak occurs when the instantaneous upward slope created by the distribution-shift
perturbation exactly equals the ordinary downward slope of the base trajectory.

For completeness, if the gate is written in terms of the cumulative post-injection LR
mass, with $S_1^{\text{cpt}}(\tau)=0$ for $\tau\leq(1-\lambda)$, the exact stationarity
condition for $\tau>(1-\lambda)$ is
\begin{equation}
\frac{\mathrm{d}L_{\text{base}}}{\mathrm{d}\tau}
+ \phi'\bigl(S_1^{\text{cpt}}(\tau)\bigr)\frac{\mathrm{d}S_1^{\text{cpt}}}{\mathrm{d}\tau}
	\bigl(aI-b\tau\bigr)
- b\phi\bigl(S_1^{\text{cpt}}(\tau)\bigr)
\;=\;0,
\label{eq:appendix_general_peak_condition}
\end{equation}
where $\phi'(S)=\beta_{\phi}E(1+ES)^{-\beta_{\phi}-1}$. In the experiments, this
one-dimensional condition can be evaluated directly along the recorded schedule.

\paragraph{Local closed form.}
To obtain intuition, approximate the base improvement rate as locally constant,
$g_{\text{base}}(\tau)\approx g_0$, and write $x=\tau-(1-\lambda)\geq0$ for elapsed progress
since injection. Under the local generalized saturating gate
$\phi(x)=1-(1+cx)^{-1}$, where $c$ collects the local rate at which the gate saturates
near the injection point, the full-loss peak solves
\begin{equation}
c(1+cx)^{-2}\bigl(aI-b((1-\lambda)+x)\bigr) - b\bigl[1-(1+cx)^{-1}\bigr] = g_0.
\end{equation}
Multiplying by $(1+cx)^2$ gives
\begin{equation}
c^2(b+g_0)x^2 + 2c(b+g_0)x + \bigl(g_0-c(aI-b(1-\lambda))\bigr) = 0.
\end{equation}
Therefore, when the injected perturbation is strong enough to overcome the initial base
improvement rate ($c(aI-b(1-\lambda))>g_0$), the positive root is
\begin{equation}
\tau_{\text{peak}}^{\text{full}}
\;=\;
(1-\lambda) + \frac{-1 + \sqrt{\frac{b+c(aI-b(1-\lambda))}{b+g_0}}}{c}.
\label{eq:appendix_full_tau_peak}
\end{equation}
If $c(aI-b(1-\lambda))\leq g_0$, the full general loss is already decreasing at the injection
point and there is no positive interior bump peak under this local approximation.

\paragraph{Relation to the perturbation-only peak.}
Setting $g_0=0$ in Eq.~\eqref{eq:appendix_full_tau_peak} recovers the auxiliary peak of
the perturbation alone,
\begin{equation}
\tau_{\Delta}
\;=\; (1-\lambda) + \frac{-1 + \sqrt{\,1 + \frac{c}{b}(aI-b(1-\lambda))\,}}{c}.
\label{eq:appendix_delta_tau_peak}
\end{equation}
Since $g_0\geq 0$ increases the denominator inside the square root,
$\tau_{\text{peak}}^{\text{full}}\leq\tau_{\Delta}$. The descending base trajectory
therefore shifts the observed bump earlier than the peak of the perturbation term alone.
Finally, $\tau_{\text{root}}=aI/b$ remains only the zero of the global recovery factor
$aI-b\tau$; it is not the observed bump peak, and a positive bump requires injection to
begin before this root under the local approximation.

\section{Domain power-law derivation}
\label{app:power_law_derivation}

We give a stylized derivation that recovers $\Delta L_d \propto r^{\mu} \tau^{\nu}$ from
a hardening-style ODE on the absorbed knowledge $K(\tau)$.

\paragraph{Setup.}
Let $K(\tau)$ denote the (notional) target-domain absorption potential indexed by the
global progress variable $\tau$. The actual loss change is still multiplied by
$\phi(\tau)$, so the adaptation term is zero before the post-injection gate turns on.
We posit that the marginal absorption rate
is driven by the available domain signal $f(r)$ and damped by the amount already
absorbed:
\begin{equation}
\frac{\mathrm{d}K}{\mathrm{d}\tau} \;=\; \kappa\,\frac{f(r)}{K^{m}},
\qquad m > 0.
\label{eq:appendix_hardening_ode}
\end{equation}

\paragraph{Power-law absorption derivation.}
Separating variables in Eq.~\eqref{eq:appendix_hardening_ode} and integrating from $0$ to $\tau$ yields
\begin{equation}
K(\tau) \;=\; \bigl[(m+1)\,\kappa\,f(r)\,\tau\bigr]^{1/(m+1)}.
\end{equation}
Setting $\nu = 1/(m+1) \in (0,1]$ and $f(r) \propto r^{k}$ gives $K(\tau) \propto r^{\mu}\,\tau^{\nu}$ with $\mu = k\,\nu$. Absorbing the resulting multiplicative constant into $\Psi$ and applying the gate $\phi(\tau)$ recovers the perturbation in Eq.~\eqref{eq:domain_loss}. $\square$

\paragraph{Caveats.}
This derivation is stylized: it treats $K(\tau)$ as a scalar ``knowledge'' variable and
assumes a specific hardening form. We do not claim it is structurally derived from
gradient-descent dynamics on a neural network. Its role is to show that a saturating
power-law form is consistent with a simple mechanistic picture; the ablation
DL-2~vs~A1 in Appendix~\ref{sec:appx_ablations}, Table~\ref{tab:appx_ablation}, provides the actual empirical evidence
that the power-law form is preferred over a linear one for calibration of $L_d$.

\section{Extended Experimental Setup and Dataset Details}
\label{app:extended_empirical_setup}

To ensure complete reproducibility of the \adislaw{} analysis and findings, this section provides comprehensive details regarding the model architecture, pre-training corpus, injection strategies, and evaluation protocols.

\subsection{Model Architectures}
\label{app:model_config}
We employ decoder-only Transformer architectures adopting the SmolLM3 structural design~\citep{bakouch2025smollm3}. All models are trained from scratch with random initialization. Across all scales, we maintain a fixed vocabulary size of $128,256$, a context length of $4096$ tokens, a head dimension of $128$, and an approximate Grouped-Query Attention (GQA) ratio of 4:1. The exact hyperparameter configurations for the four model scales evaluated ($115\text{M}, 366\text{M}, 895\text{M}, \text{and } 1.67\text{B}$) are detailed in Table~\ref{tab:model_architectures}.

\begin{table}[htbp]
\centering
\caption{Architectural hyperparameter configurations for the four model scales evaluated. $N$ refers to the approximate parameter count.}
\label{tab:model_architectures}
\small
\begin{tabular}{lcccccc}
\toprule
\textbf{Model Alias} & \textbf{$N$} & \textbf{Layers} & \textbf{Hidden Size} & \textbf{Attn Heads} & \textbf{KV Heads} & \textbf{Intermediate Size} \\
\midrule
Tiny   & $115\text{M}$  & 10 & 512  & 4  & 1 & 2752  \\
Mini   & $366\text{M}$  & 12 & 1024 & 8  & 2 & 5504  \\
Middle & $895\text{M}$  & 16 & 1536 & 12 & 3 & 8192  \\
Large  & $1.67\text{B}$ & 18 & 2048 & 16 & 4 & 11008 \\
\bottomrule
\end{tabular}
\end{table}

\subsection{Base Pre-training Config \& Data Budgets}
The general-domain base pre-training utilizes the \textbf{FineWeb-Edu} dataset~\citep{penedo2024fineweb}. Models are optimized using a Warmup-Stable-Decay (WSD) learning rate scheduling strategy. Across all data budgets $D_{\text{total}}$, the warmup phase is fixed at $2,000$ steps, and the learning rate decays completely to zero during the final $20\%$ of the training steps (the decay phase size is denoted as $D_{\text{decay}}$). The global batch size is maintained at $128$, achieving $128 \times 4096 \approx 0.5\text{M}$ tokens per step. The base pre-training data budget configurations are summarized in Table~\ref{tab:pretrain_configs}.

\begin{table}[htbp]
\centering
\caption{Base pre-training configurations establishing the base trajectories before domain injection. $D_{\text{decay}}$ represents the number of tokens in the $20\%$ decay phase.}
\label{tab:pretrain_configs}
\small
\setlength{\tabcolsep}{4.5pt}
\begin{tabular}{lccccc}
\toprule
\textbf{Total Budget} ($D_{\text{total}}$) & \textbf{Peak LR} & \textbf{Total Steps} & \textbf{Warmup Steps} & \textbf{Decay Steps} & \textbf{Decay Tokens} ($D_{\text{decay}}$) \\
\midrule
25B & $3\times 10^{-4}$ & $47,684$  & $2,000$ & $9,537$ & 5B \\
50B & $3\times 10^{-4}$ & $95,368$  & $2,000$ & $19,074$ & 10B \\
100B & $3\times 10^{-4}$ & $190,735$ & $2,000$ & $38,147$ & 20B \\
\bottomrule
\end{tabular}
\end{table}

\subsection{Dataset Descriptions}
\label{app:dataset_details}
To rigorously evaluate \adislaw{} under varied distribution shifts, we utilized combinations of publicly available and internal proprietary corpora. 
\begin{itemize}
    \item \textbf{General Base Corpus:} We utilize the \textbf{FineWeb-Edu} dataset~\citep{penedo2024fineweb}, a corpus of educational web text, for foundational pre-training.
    \item \textbf{Mathematics:} The mathematics domain injection relies on \textbf{InfiWebMath} (\textbf{InfiMM-WebMath-40B})~\citep{han2024infimm} (a curated subset of mathematical web data).
    \item \textbf{Code:} The programming domain utilizes \textbf{StackEdu}~\citep{allal2025smollm2}, a corpus of educational code filtered from The Stack v2\citep{lozhkov2024starcoder}.
    \item \textbf{BioMedicine:} The biomedical corpus (\textbf{\texttt{BioMed}}, \textbf{Biomed-Enriched}) consists of publicly available \textbf{PubMed} abstracts and full-text archives~\citep{touchent2025biomed}.
    \item \textbf{Finance:} The financial corpus (\textbf{\texttt{Finance}}) utilizes an internal, proprietary text collection (consisting of anonymized market reports and financial filings).
\end{itemize}

\subsection{Domain Datasets and Injection Strategy Grids}
During the continual pre-training (CPT) phase within the learning rate decay region, we inject data from four specialized domains to form the post-annealing distributions.

Our sweeping strategy explicitly controls three coupled variables governing the injection dynamics:
\begin{itemize}
    \item \textbf{Decay-phase injection fraction} ($\lambda_{\text{decay}} \in \{0.25, 0.50, 0.80\}$): The proportion of the decay phase budget assigned to CPT. Higher $\lambda_{\text{decay}}$ corresponds to an earlier start and a longer duration. This dictates the global injection fraction via $\lambda = (D_{\text{decay}} / D_{\text{total}}) \cdot \lambda_{\text{decay}}$.
    \item \textbf{Mixture ratio} ($r \in \{0.25, 0.50, 0.80\}$): The fraction of tokens within the CPT mixture drawn purely from the domain corpus $d_o$.
    \item \textbf{Re-warmup peak LR} ($\eta \in \{5\times 10^{-5}, 1\times 10^{-4}, 3\times 10^{-4}\}$): The reset learning rate amplitude upon domain injection.
\end{itemize}

By varying the baseline scale (total budget $D$ or parameter count $N$) and the CPT configuration ($(\lambda_{\text{decay}}, r, \eta)$), we populate a dense experimental grid. Table~\ref{tab:injection_grid} summarizes the archetypal injection strategies deployed.

\begin{table}[htbp]
\centering
\caption{Representative configuration sweep mapping the $(\lambda_{\text{decay}}, r, \eta)$ hyperparameter space to strategy archetypes (e.g., late vs.\ early injection, high vs.\ low domain saturation).}
\label{tab:injection_grid}
\small
\begin{tabular}{lccl}
\toprule
\shortstack[l]{\textbf{Decay Injection}\\\textbf{Fraction} ($\lambda_{\text{decay}}$)} & \shortstack{\textbf{Mixture Ratio}\\$r$} & \shortstack{\textbf{Re-warmup LR}\\($\eta$)} & \textbf{Strategy Archetype} \\
\midrule
$25\%$ & $50\%$ & $3\times 10^{-4}$ & Late injection, High LR \\
$50\%$ & $25\%$ & $3\times 10^{-4}$ & Mid injection, Low ratio, High LR \\
$50\%$ & $50\%$ & $3\times 10^{-4}$ & Mid injection, Mid ratio, High LR \\
$50\%$ & $50\%$ & $1\times 10^{-4}$ & Mid injection, Mid ratio, Mid LR \\
$50\%$ & $50\%$ & $5\times 10^{-5}$ & Mid injection, Mid ratio, Low LR \\
$50\%$ & $80\%$ & $3\times 10^{-4}$ & Mid injection, High ratio, High LR \\
$80\%$ & $50\%$ & $3\times 10^{-4}$ & Early injection, Mid ratio, High LR \\
\bottomrule
\end{tabular}
\end{table}

This design inherently produces comprehensive experimental grids for validation:
\begin{enumerate}
    \item \textbf{Data-Scaleup Sets (84 configurations):} Fixing the model size at $115\text{M}$ and iterating through three varying total pre-training data budgets $D_{\text{total}} \in \{25\text{B}, 50\text{B}, 100\text{B}\}$ across the chosen configurations and domains.
    \item \textbf{Model-Scaleup Sets (56 configurations):} Fixing the pre-training data volume at $50\text{B}$ and scaling through four model sizes up to $1.67\text{B}$ parameters.
\end{enumerate}

\subsection{Evaluation Configurations \& Metric Details}
To systematically evaluate the capability of \adislaw{} to generalize and forecast, we split the experimental combinations into fitting datasets and purely held-out evaluation sets using four distinct protocols. Specifically:
\begin{itemize}
    \item \textbf{D-LOO \& M-LOO (Interpolation):} Leave-One-Out validation. We iteratively exclude one data scale (or one model scale) from the training pool to serve as the evaluation target. This measures the law's ability to bridge the gap between known smaller and larger scales.
    \item \textbf{D-Up \& M-Up (Extrapolation):} Strict upwards extrapolation. For example, \textbf{M-Up} utilizes solely the trajectories of $115\text{M}$, $366\text{M}$, and $895\text{M}$ models to zero-shot predict the convergence dynamics and tail losses of the unseen $1.67\text{B}$ scale model. No information from the target scale is leaked into the optimizer.
\end{itemize}

In all fitting routines, general loss ($L_g$) and domain loss ($L_d$) are resolved independently applying L-BFGS-B optimization against the robust Huber Loss (with $\delta=0.05$) across $10$ independent random restarts to circumvent local minima. The scaling parameter $\alpha_N$ governing compute-optimality is frozen at $\approx 0.2$, exhibiting stable transferability across domains.

\subsection{Compute Resources}
\label{app:compute_resources}
All models, spanning from 115M to 1.67B parameters with pre-training token budgets up to 100B, were trained using a high-performance compute cluster equipped with 64 NVIDIA B200 GPUs. The entire experimental pipeline---encompassing base pre-training, extensive continual domain injection sweeping across hundreds of structural combinations, and rigorous held-out evaluations---required approximately one month of continuous wall-clock time on this hardware configuration.

\section{Extrapolation Details}
\label{sec:appx_extrapolation_details}

\begin{figure}[!t]
  \centering
  \includegraphics[width=0.92\linewidth]{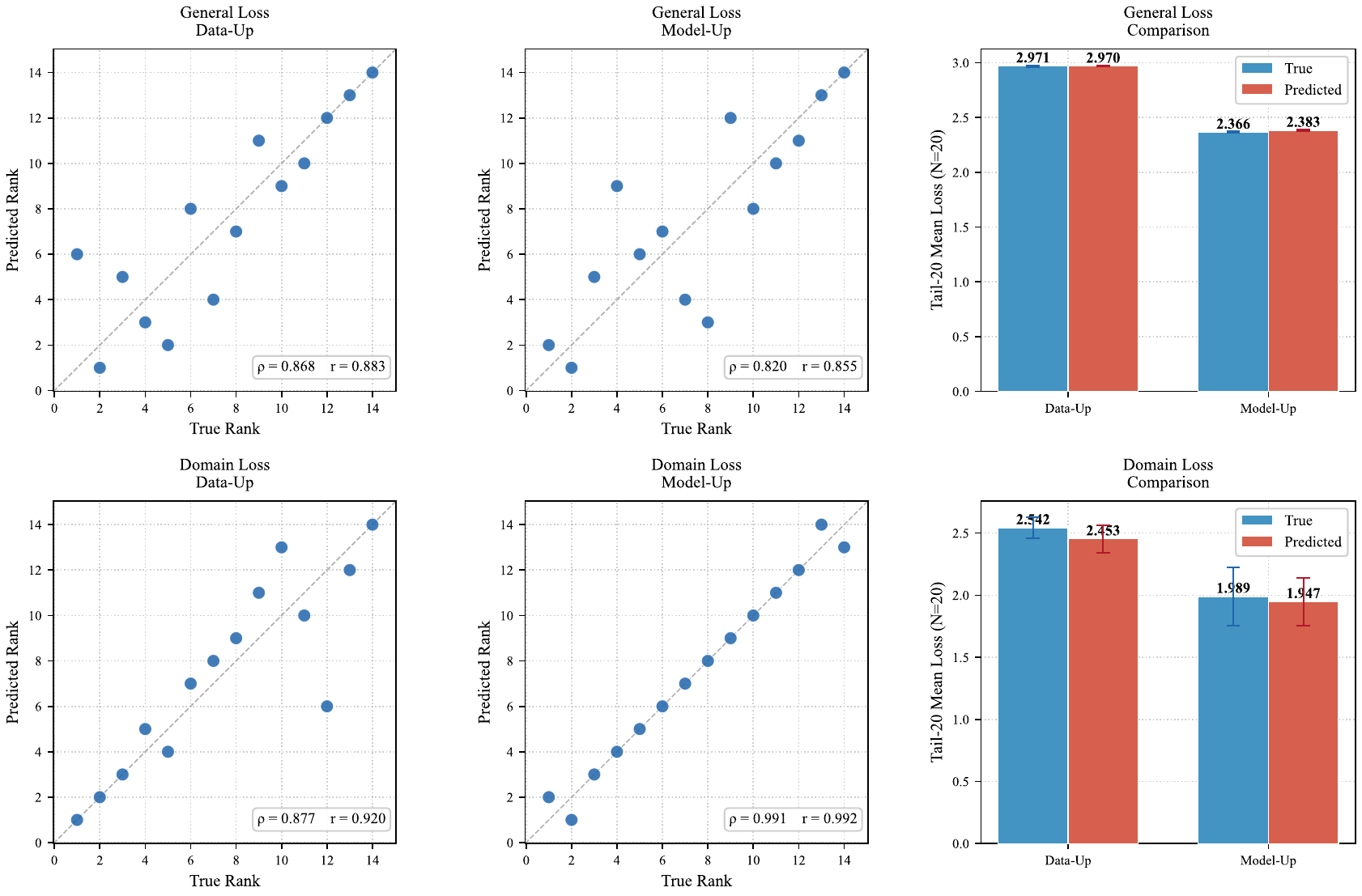}
  \caption{\textbf{Comprehensive final-loss prediction under upward extrapolation.}
  \textbf{Top row:} general loss predictive performance.
  \textbf{Bottom row:} domain loss predictive performance.
  \textbf{Scatter panels (left and center):} per-experiment true vs.\ predicted rank for D-Up (left) and M-Up (center). Points pool \texttt{Finance} and \texttt{BioMed}, annotated with Spearman $\rho$ and Pearson $r$. \textbf{Bar panels (right):} mean tail-20 loss across all held-out strategies, with $\pm 1$ std error bars.}
  \label{fig:appx_final_loss_full}
\end{figure}

In this section, we provide extended visualizations for the cross-scale extrapolation experiments discussed in Section~\ref{subsec:exp_extrapolation}.
Figure~\ref{fig:appx_final_loss_full} presents the complete final-loss prediction analyses, including both general loss (demonstrating the model's preservation of general knowledge) and domain loss.
As shown, \adislaw{} maintains strong predictive correlations across both objectives.

\subsection{Fitting stability and confidence intervals}
\label{app:fitting_uncertainty}
We quantify two distinct sources of predictive uncertainty.

First, we repeated fitting across 100 distinct optimizer initializations and random seeds. We report the \textbf{mean $\pm$ standard deviation} and \textbf{95\% Student-$t$ confidence interval of the mean}:

\begin{center}
\small
\begin{tabular}{lllrr}
\toprule
\textbf{Setting} & \textbf{Branch} & \textbf{Metric} & \textbf{Mean $\pm$ SD} & \textbf{95\% CI} \\
\midrule
D-Up & General & Spearman       & $0.9131 \pm 0.0082$   & $[0.9115, 0.9147]$ \\
D-Up & General & Relative error & $0.758\% \pm 0.032\%$ & $[0.752\%, 0.764\%]$ \\
D-Up & Domain  & Spearman       & $0.9603 \pm 0.0046$   & $[0.9594, 0.9612]$ \\
D-Up & Domain  & Relative error & $2.833\% \pm 0.176\%$ & $[2.798\%, 2.868\%]$ \\
\midrule
M-Up & General & Spearman       & $0.8990 \pm 0.0051$   & $[0.8980, 0.9000]$ \\
M-Up & General & Relative error & $0.829\% \pm 0.011\%$ & $[0.827\%, 0.831\%]$ \\
M-Up & Domain  & Spearman       & $0.9580 \pm 0.0055$   & $[0.9569, 0.9591]$ \\
M-Up & Domain  & Relative error & $4.196\% \pm 0.047\%$ & $[4.187\%, 4.205\%]$ \\
\bottomrule
\end{tabular}
\end{center}

Second, we performed a configuration-level refit bootstrap. Each replicate resamples complete trajectories, rather than correlated checkpoints, and refits ADIS-Law before evaluation. The resulting 95\% bootstrap percentile intervals are:

\begin{center}
\small
\begin{tabular}{lllr}
\toprule
\textbf{Setting} & \textbf{Branch} & \textbf{Metric} & \textbf{95\% CI} \\
\midrule
D-Up & General & Spearman       & $[0.834, 0.932]$ \\
D-Up & General & Relative error & $[0.641\%, 0.961\%]$ \\
D-Up & Domain  & Spearman       & $[0.899, 0.965]$ \\
D-Up & Domain  & Relative error & $[2.118\%, 3.899\%]$ \\
\midrule
M-Up & General & Spearman       & $[0.863, 0.916]$ \\
M-Up & General & Relative error & $[0.722\%, 0.953\%]$ \\
M-Up & Domain  & Spearman       & $[0.916, 0.968]$ \\
M-Up & Domain  & Relative error & $[3.870\%, 4.761\%]$ \\
\bottomrule
\end{tabular}
\end{center}

These results demonstrate stability across optimizer initializations and resampled configurations.

\section{Detailed Strategy Selection under \texorpdfstring{$\varepsilon$}{epsilon}-Constraint}
\label{sec:appx_pareto_details}

The Pareto frontier contains multiple mutually non-dominating strategies; deploying
one in practice requires committing to a single configuration. A natural approach is
$\varepsilon$-constraint scalarization: select the strategy that minimizes domain
loss subject to $L_g \leq L_g^{\min} \cdot (1 + \varepsilon)$, where $\varepsilon$
encodes the practitioner's tolerance for general-loss degradation. This formulation
exploits the fact that \adislaw{} predicts domain loss more robustly than general
loss across scales (Dom.\ $\rho > 0.90$ in all settings), using the general-loss
constraint only to exclude the region where prediction is least reliable.

We apply the same $\varepsilon$-constraint to both the predictor's and oracle's
Pareto frontiers, varying $\varepsilon$ from $0.001$ to $0.20$, and compare the
selected strategies. Under D-Up, for $\varepsilon \geq 0.02$, the predictor and
oracle select identical ($\lambda_{\text{decay}}$, $r$) combinations ($0.50$, $0.90$), disagreeing
only on $\eta$ ($1\times10^{-4}$ vs.\ $1.5\times10^{-4}$); the
exact match rate is $25\%$, with mean $\Delta\lambda_{\text{decay}} = 0.011$ and
$\Delta r = 0.007$. Under M-Up, the predictor consistently recommends a slightly
higher injection duration fraction than the oracle ($\lambda_{\text{decay}} = 0.60$ vs.\ $0.50$), but $r$
is matched closely ($0.90$) across all $\varepsilon$; the exact match
rate is $10.7\%$, with $\Delta\lambda_{\text{decay}} = 0.086$ and $\Delta r = 0.014$.
In both protocols, the parameter differences are small and concentrated in
$\eta$ and $\lambda_{\text{decay}}$, while $r$---the knob with the shortest
causal path through the ADIS-Law formula---is the most reliably predicted.

\section{Detailed Ablation Study Metrics}
\label{sec:appx_ablations}

We ablate the architectural choices in \adislaw{} to determine which components
are strictly necessary. Each variant changes exactly one component relative to the full model; all metrics are averaged across four domains and four evaluation protocols (D-LOO, M-LOO, D-Up, M-Up).

\begin{table}[htbp]
\centering
\caption{Mechanistic ablation across four domains and four evaluation protocols. $\Delta\rho$ is the absolute change relative to \adislaw{} full.}
\label{tab:appx_ablation}
\small
\begin{tabular}{ll ccc ccc}
\toprule
\textbf{ID} & \textbf{Variant}
& \multicolumn{3}{c}{\textbf{General}} & \multicolumn{3}{c}{\textbf{Domain}} \\
& & $\rho$ & Err\% & $\Delta\rho$
  & $\rho$ & Err\% & $\Delta\rho$ \\
\midrule
A1   & Ours Full                 & \textbf{0.911} & \textbf{0.85\%} & ---
                                 & \textbf{0.954} & \textbf{5.23\%} & --- \\
\midrule
\multicolumn{8}{l}{\small\textit{General-loss perturbation (GL)}} \\
\midrule
GL-2 & Ratio-Only                & 0.820 & 1.11\% & $\mathbf{-0.091}$
                                 & 0.959 & 5.38\% & $+0.005$ \\
GL-3 & Power-Law                 & 0.921 & 0.83\% & $+0.010$
                                 & 0.958 & 5.20\% & $+0.004$ \\
\midrule
\multicolumn{8}{l}{\small\textit{Domain-loss absorption (DL)}} \\
\midrule
DL-2 & Linear Adapt              & 0.910 & 0.86\% & $-0.001$
                                 & 0.707 & 22.63\%& $\mathbf{-0.247}$ \\
DL-3 & Dose Coupled              & 0.911 & 0.87\% & $+0.000$
                                 & 0.886 & 5.65\% & $\mathbf{-0.068}$ \\
\midrule
\multicolumn{8}{l}{\small\textit{Saturation gate ($\phi$)}} \\
\midrule
PHI-1& Exponential               & 0.915 & 0.84\% & $+0.004$
                                 & 0.678 & 6.33\% & $\mathbf{-0.276}$ \\
PHI-2& Step-wise                 & 0.910 & 0.85\% & $-0.001$
                                 & 0.644 & 6.98\% & $\mathbf{-0.310}$ \\
\bottomrule
\end{tabular}
\end{table}

\FloatBarrier
\emph{(i)~The generalized saturating gate $\phi$ is the single most critical component.}
Replacing $\phi$ with an exponential gate (PHI-1) or a step function (PHI-2) leaves
Gen.\ $\rho$ virtually unchanged but collapses Dom.\ $\rho$ from $0.954$ to
$0.678$ and $0.644$, respectively ($\Delta = -0.28$ and $-0.31$). Exponential
saturation is too abrupt; step activation lacks the smooth transition needed for
the network's gradual acceptance of out-of-distribution data. The MM-specific
saturating shape is irreplaceable for modeling domain adaptation dynamics.

\emph{(ii)~Power-law absorption ($r^{\mu}\tau^{\nu}$) is essential for domain loss.}
Replacing it with a linear form (DL-2, $\Psi \cdot r \cdot \tau$) destroys
Dom.\ $\rho$ ($0.954 \to 0.707$, $\Delta = -0.247$) and inflates Dom.\ Err\%
from $5.23\%$ to $22.63\%$, confirming that domain data confers
diminishing marginal returns that must be captured by power-law exponents.
Replacing $r$ with the coupled dose $I = r \cdot \eta/\eta_0$ in the absorption
term (DL-3) causes a smaller but clear degradation (Dom.\ $\Delta = -0.068$),
proving that the absorption side depends on the data mixture ratio $r$ rather than
on the LR-coupled intensity---the opposite of the forgetting side.

\emph{(iii)~The dose coupling $I = r \cdot \eta/\eta_0$ is necessary for general loss.}
Removing the LR coupling from the forgetting term (GL-2, using $r$ alone) drops
Gen.\ $\rho$ from $0.911$ to $0.820$ ($\Delta = -0.091$) while leaving Dom.\ $\rho$
unaffected. Together with DL-3, this establishes a clean asymmetry: general-loss
forgetting is driven by the combined intensity of data volume and learning rate
(dose), while domain-loss absorption is driven by the data mixture ratio ($r$) alone.

\section{Extended Pareto Optimization Analysis: Finance Domain}
\label{appx:pareto_finance}

In Section~\ref{subsec:exp_pareto}, we presented the predictive optimization capabilities of \adislaw{} on the \texttt{BioMed} domain. To verify that our findings generalize to domains with significantly different distribution shifts, we additionally evaluate the Pareto optimization capabilities on the Finance domain.

\subsection{Quantitative Comparison: Finance vs. BioMed}
Table~\ref{tab:pareto_summary} summarizes the global ranking fidelity, Pareto frontier overlap, and decision quality metrics for both domains. Across both Data-Up (extrapolating from 50B to 100B tokens) and Model-Up (extrapolating from up to 895M to 1.67B parameters), \adislaw{} achieves exceptional ranking correlations and low Relative Errors. The Mean Relative Regret when applying the predictor's recommended optimal strategy is consistently below $3\%$, indicating robust utility across different datasets.

\begin{table}[htbp]
\centering
\caption{Comprehensive Comparison of Pareto Strategy Prediction (Finance vs. BioMed). $\rho$ denotes Spearman Rank Correlation. Regret evaluates the performance drop when deploying the proxy-recommended optimal strategy compared to the true Oracle strategy.}
\label{tab:pareto_summary}
\small
\begin{tabular}{l l cc cc c c}
\toprule
\textbf{Extrapolation} & \textbf{Domain} & \multicolumn{2}{c}{\textbf{Spearman $\rho$} $\uparrow$} & \multicolumn{2}{c}{\textbf{Rel. Err $\varepsilon_{\text{rel}}$} $\downarrow$} & \textbf{Chamfer} $\downarrow$ & \textbf{Mean Regret} $\downarrow$ \\
& & Gen. & Dom. & Gen. & Dom. & \textbf{Dist.} & \\
\midrule
Data-Up & \texttt{Finance} & 0.989 & 0.986 & 0.45\% & 5.38\% & 0.0749 & 0.90\% \\
Data-Up & \texttt{BioMed} & 0.994 & 0.977 & 0.96\% & 3.36\% & 0.0588 & 0.37\% \\
\midrule
Model-Up & \texttt{Finance} & 0.794 & 0.908 & 1.18\% & 9.92\% & 0.0684 & 1.93\% \\
Model-Up & \texttt{BioMed} & 0.858 & 0.914 & 0.79\% & 3.91\% & 0.0381 & 2.92\% \\
\bottomrule
\end{tabular}
\end{table}

\subsection{Finance Target-Scale Pareto Visualization}
\begin{figure}[ht!]
  \centering
  \includegraphics[width=0.98\linewidth]{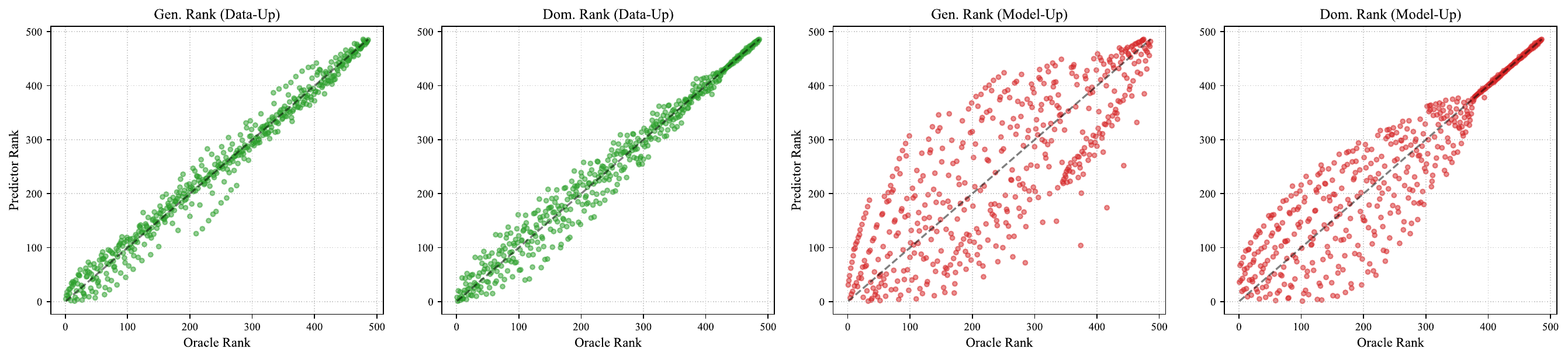}
  \caption{\textbf{Predicted vs.\ oracle rank across 486 synthetic policies on \texttt{Finance}.} Global correlations remain tight with minimal noise, mimicking the stability seen on BioMed.}
  \label{fig:finance_pareto_scatter}
\end{figure}

\begin{figure}[ht!]
  \centering
  \includegraphics[width=0.84\linewidth]{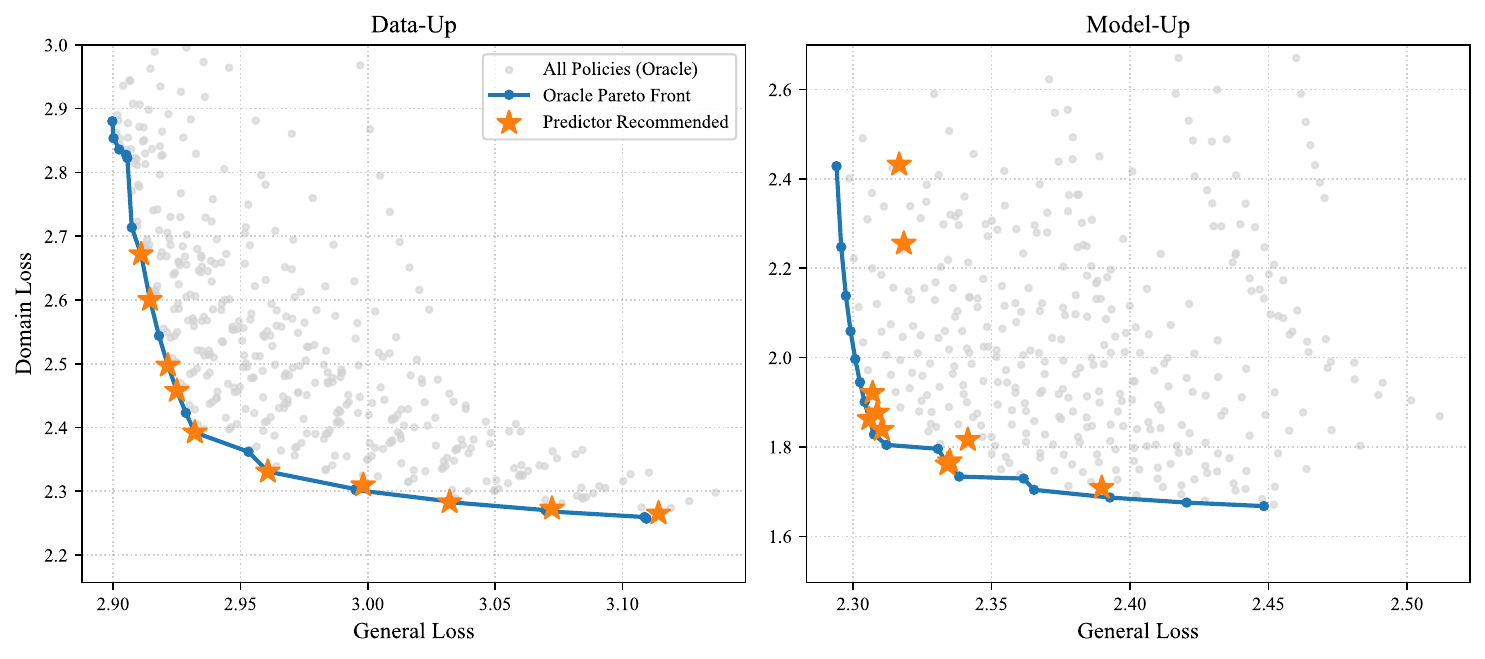}
  \caption{\textbf{Finance Pareto frontier alignment.} The proxy-recommended strategies (stars) closely trace the true target-scale frontier (blue line).}
  \label{fig:finance_pareto_front}
\end{figure}

Figures~\ref{fig:finance_pareto_scatter} and \ref{fig:finance_pareto_front} visualize the surrogate-predicted strategies mapped against the dense 486-policy target-scale \texttt{Finance} oracle evaluation. Much like \texttt{BioMed}, the \texttt{Finance} recommendations closely hug the true oracle frontier, again validating the geometric consistency of \adislaw{}.

\section{Post-Annealing Domain Injection}
\label{app:exp_traditional_cpt}

The main experiments inject domain data \emph{during} the annealing (decay) window,
reusing part of the base decay budget. A stricter test of the perturbation formulation
is whether it extends to the setting where injection begins only \emph{after} annealing
has fully completed. In this protocol, pre-training is run to completion, and domain
data is appended from the final checkpoint with a fresh learning rate schedule. This
increases the total token budget from $D_{\text{base}}$ to $D_{\text{base}}+D_{\text{cpt}}$,
so injection occurs at a late global progress fraction
$\tau_d = D_{\text{base}}/(D_{\text{base}}+D_{\text{cpt}})$ rather than within the decay
window. If \adislaw{} remains predictive under this regime shift, it suggests that the
perturbation geometry captures a structural property of domain injection that is
independent of when injection occurs relative to the pre-training schedule. We evaluate
this on \texttt{BioMed}.

Two leave-one-out protocols are tested. \textbf{D-LOO} holds out one data budget
($25$B, $50$B, or $100$B) at a fixed model scale ($N = 115$M); \textbf{M-LOO} holds out
one model scale ($115$M, $366$M, $895$M, or $1.67$B) at a fixed data budget
($D_{\text{base}} = 50$B). In each fold, \adislaw{} is fit on the training scales and
evaluated on the held-out scale.

\begin{table}[!htbp]
\centering
\caption{Post-annealing domain injection on \texttt{BioMed}. \adislaw{} is evaluated
under leave-one-out protocols across data budgets and model scales, reporting both
pre-training (PT) and CPT-phase metrics.}
\label{tab:traditional_cpt}
\small
\begin{tabular}{lcccc}
\toprule
\textbf{Protocol} & \textbf{Gen.\ $\rho$} $\uparrow$ & \textbf{Gen.\ Err\%} $\downarrow$ & \textbf{Dom.\ $\rho$} $\uparrow$ & \textbf{Dom.\ Err\%} $\downarrow$ \\
\midrule
\multicolumn{5}{l}{\small\textit{PT phase}} \\
\midrule
D-LOO & 0.987 & 0.69\% & 0.937 & 1.22\% \\
M-LOO & 0.987 & 1.30\% & 0.934 & 1.33\% \\
\midrule
\multicolumn{5}{l}{\small\textit{CPT phase}} \\
\midrule
D-LOO & 0.908 & 1.00\% & 0.977 & 3.84\% \\
M-LOO & 0.904 & 1.34\% & 0.982 & 2.85\% \\
\bottomrule
\end{tabular}
\end{table}

\FloatBarrier
Table~\ref{tab:traditional_cpt} reports the results. The PT phase is predicted with
high fidelity across both protocols (Gen.\ $\rho = 0.987$, Gen.\ Err $< 1.4\%$),
confirming that the base trajectory formulation transfers without modification to the
post-annealing setting. For the CPT phase, general-loss prediction is stable
(Gen.\ $\rho \approx 0.91$, Gen.\ Err $< 1.4\%$), and domain-loss prediction is strong
in both settings: Dom.\ $\rho = 0.977$ for D-LOO and $0.982$ for M-LOO, with
Dom.\ Err below $4\%$. Notably, the cross-model-scale domain-loss ranking is the highest
observed across all experimental settings in this paper (Dom.\ $\rho = 0.982$),
indicating that the perturbation formulation transfers cleanly across model scales when
injection occurs after the base run.

These results demonstrate that \adislaw{} is not merely a curve fit to annealing-window
injection. The perturbation geometry generalizes to post-annealing injection without
modification, suggesting that the separation of base trajectory and domain adaptation
dynamics in Eqs.~\eqref{eq:general_loss}--\eqref{eq:domain_loss} captures a structural
property of domain injection that is largely independent of when injection occurs
relative to the pre-training schedule.

\end{document}